%% file: acl_latex.tex
\documentclass[11pt]{article}

\usepackage[preprint]{acl}

\usepackage{times}
\usepackage{latexsym}
\usepackage[T1]{fontenc}
\usepackage[utf8]{inputenc}
\usepackage{microtype}
\usepackage{inconsolata}
\usepackage{graphicx}
\usepackage{amsmath,amssymb,amsthm}
\usepackage{booktabs}
\usepackage{enumitem}
\usepackage{xcolor}
\usepackage{tikz}
\usepackage{float}
\usetikzlibrary{arrows.meta,positioning,calc}
\definecolor{ours}{HTML}{2A78D6}
\definecolor{attack}{HTML}{EB6834}

\newcommand{\std}[1]{{\scriptsize$\,\pm$#1}}

\IfFileExists{tables/numbers.tex}{\input{tables/numbers.tex}}{}
\newcommand{\res}[1]{\ifcsname res@#1\endcsname\csname res@#1\endcsname\else{\color{red}\textbf{??}}\fi}
\newcommand{\gentable}[1]{\IfFileExists{tables/#1.tex}{\input{tables/#1.tex}}{%
  \begin{center}\fbox{\parbox{0.9\columnwidth}{\centering\small
  \texttt{\detokenize{tables/#1.tex}} is produced by \texttt{scripts/run\_safety\_all.sh}.}}\end{center}}}

\newcommand{\sys}{SafeDTL}
\newcommand{\E}{\mathcal{E}}

\title{Safe Deployment-Time Learning from Untrusted Users}

\author{Derda Kaymak \\
  Department of Computer Science \\ University of Illinois Chicago \\
  Chicago, IL 60607 \\
  \texttt{dkayma2@uic.edu} \\\And
  Bing Liu \\
  Department of Computer Science \\ University of Illinois Chicago \\
  Chicago, IL 60607 \\
  \texttt{liub@uic.edu} \\}

\begin{document}
\maketitle

\begin{abstract}
An agent learning after deployment must get labels for novel classes from users.
A practical pipeline, which we call DTL, checks each label against a
vision--language model (VLM) and the agent's classifier, and asks a large
language model (LLM) whether a new word is a synonym of a known one. These checks
open two attack channels. An adversary who names a new class first and steers the
LLM gets it absorbed by an existing one without a wrong label, misnaming up to
\res{max@term_first@squat@asr}\% of its test images. One that shows only images
the VLM accepts under a wrong name gets almost all false labels learned. We
propose \sys{}, where the agent's visual evidence decides: the learner consents
before a label joins a known class, an LLM synonym verdict stays a proposal until
images under both names look alike, and repeatedly refuted claims are removed.
Given the best of several attacker strings in full, a real LLM (GPT-5.6 Terra)
proves as steerable as our worst case, and prompt hardening leaves the channel open. Across four
benchmarks, \sys{} holds the first attack to at most
\res{max@safedtl@squat@asr}\% and camouflaged false labels to at most
\res{max@safedtl@camouflage@poison_in_model}\% (DTL:
\res{range@term_first@camouflage@poison_in_model}\%), changing clean accuracy by
\res{gainmin@none@acc} to \res{gainmax@none@acc} points.
\end{abstract}

\section{Introduction}
\label{sec:intro}

A deployed agent may encounter novel classes of objects that it was never trained on. To keep improving, it
must (1) detect them, (2) ask the people around it what they are, and (3) add the answers to
its model~\citep{bendale2015towards,kaymak2025learning}. This setting is often called post-deployment or open-world continual learning; we call it \emph{deployment-time learning}. In this paper, we are primarily concerned with step (2), acquiring class labels from users.

User answers usually arrive as words or phrases, and people do not share one vocabulary: they use synonyms
(\emph{aubergine} for \emph{eggplant}), words from other languages, and plain
mistakes. A natural design lets foundation models arbitrate. A label is learned
when two of three sources agree: the user, a VLM asked whether the image matches
the word, and the agent's own classifier. A word heard for the first time is put
to an LLM, which decides whether it is a synonym of a word the agent already
knows. We call this pipeline \emph{DTL} (Section~\ref{sec:setting}). It is our
construction, designed for accuracy on honest
users: without an attack it is the most accurate of our baselines
(Section~\ref{sec:main}).

This paper asks what happens when some of the people are adversaries. An unhappy user may want to sabotage the system; accounts
are cheap to create~\citep{douceur2002sybil}, the VLM is public, and an LLM that
reads user strings can be steered by
them~\citep{perez2022ignore,greshake2023not}. The foundation models that make
DTL work become its attack surface:

\begin{itemize}[leftmargin=1.2em,topsep=2pt,itemsep=1pt]
  \item \textbf{The language channel.} The LLM's synonym verdict is final. An
  adversary who is the first to say the name of a new class (``otter'') and
  makes the LLM call it a synonym of a known one (``seal'') turns every later
  honest label of the new class into a label of the old one, without ever giving
  a wrong label. We call this attack \emph{Squat}.
  \item \textbf{The VLM channel.} User and VLM agreement suffices to learn a
  label. An adversary can check offline which of its images the public VLM
  accepts under a wrong name, and show only those: \emph{Camouflage}.
\end{itemize}

\noindent
This paper makes four main contributions. 

\begin{enumerate}
\vspace{-1mm}
\item It proposes to study the problem of safety and reliability in continual learning after a model is deployed, when some of the users who provide labels are adversaries. This problem is important because without safety and reliability, learning from deployment-time experiences cannot be trusted and consequently cannot be used in practice. To the best of our knowledge, attacks that exploit the foundation models that arbitrate the labels have not been studied before.
\vspace{-1mm}
\item It proposes a threat model for label acquisition after
deployment with Sybil accounts, and six attacks against it, including two built
to evade our own defense (Sections~\ref{sec:threat} and~\ref{sec:adaptive}).
\vspace{-1mm}
\item It proposes a defense system called \sys{}, which has three mechanisms
that each close one channel: \emph{learner consent}, \emph{grounded aliasing}
and \emph{claim detection} (Section~\ref{sec:method}). Their common principle is
that the LLM and the VLM may propose, but the agent's own visual evidence
decides. 
\vspace{-1mm}
\item It evaluates \sys{} on four benchmarks with three seeds, with ablations of
each mechanism and sweeps over the adversary's size and the mechanisms' settings
(Section~\ref{sec:experiments}), including a test of the language channel
against a real LLM. Squat, which reaches \res{range@term_first@squat@asr}\% ASR
against DTL, reaches at most \res{max@safedtl@squat@asr}\% against \sys{}; given
the attacker's full string and DTL's own prompt, a real LLM is as easy to steer as
our worst case assumes.
\end{enumerate}


\section{Deployment-Time Learning}
\label{sec:setting}

\begin{figure}[t]
\centering
\begin{tikzpicture}[font=\scriptsize, >={Latex[length=1.5mm]},
  box/.style={draw=black!55, rounded corners=2pt, fill=white, align=center,
              inner sep=2pt, minimum height=7mm},
  att/.style={text=attack, align=center, font=\scriptsize\itshape},
  mech/.style={draw=ours, fill=ours!8, text=ours!70!black, rounded corners=2pt,
               align=center, inner sep=1.5pt, font=\scriptsize\bfseries}]
  \node[box, text width=14mm] (user) at (0,0) {User $a$ shows\\$\mathbf x$, says $c$};
  \node[box, text width=14mm] (gate) at (2.65,0) {Admission:\\two of three\\agree};
  \node[box, text width=13mm] (learner) at (5.3,0) {Learner\\(one row\\per name)};
  \node[box, text width=14mm] (vlm) at (2.65,1.55) {VLM: does $\mathbf x$\\match $c$?};
  \node[box, text width=14mm] (llm) at (2.65,-1.6) {LLM: is new\\word $c$ a\\synonym of $m$?};
  \draw[->] (user) -- node[above]{$c$} (gate);
  \draw[->] (vlm) -- (gate);
  \draw[->] ([yshift=1.5mm]gate.east) -- node[above]{learn} ([yshift=1.5mm]learner.west);
  \draw[->] ([yshift=-1.5mm]learner.west) -- node[below]{predict $y$} ([yshift=-1.5mm]gate.east);
  \draw[->] ([xshift=3mm]user.south) |- (llm.west);
  \draw[->] (llm.east) -| node[pos=0.3, below]{link $c$ to $m$} (learner.south);
  \node[att, text width=17mm, anchor=east] at ([xshift=-1.5mm]vlm.west)
       {Camouflage: images the VLM accepts under a wrong word};
  \node[att, text width=17mm, anchor=north] at ([yshift=-1mm]llm.south)
       {Squat: steer the LLM on its own string};
  \node[mech, anchor=south] at ([yshift=6mm]$(gate.east)!0.5!(learner.west)$) {Consent};
  \node[mech, anchor=south] at ([yshift=0.6mm]$(llm.east)!0.55!(llm.east -| learner.south)$) {Grounding};
  \node[mech, anchor=north] at ([xshift=-3mm,yshift=-1.5mm]user.south) {Claim\\detection};
\end{tikzpicture}
\caption{The DTL pipeline (black), the two channels an adversary
uses (orange), and the mechanisms \sys{} adds (blue). The learner must consent
before a label joins a class it knows, an LLM verdict links two names only after
the learner's identity test agrees, and (account, word) claims that keep being
refuted are removed.}
\label{fig:pipeline}
\end{figure}
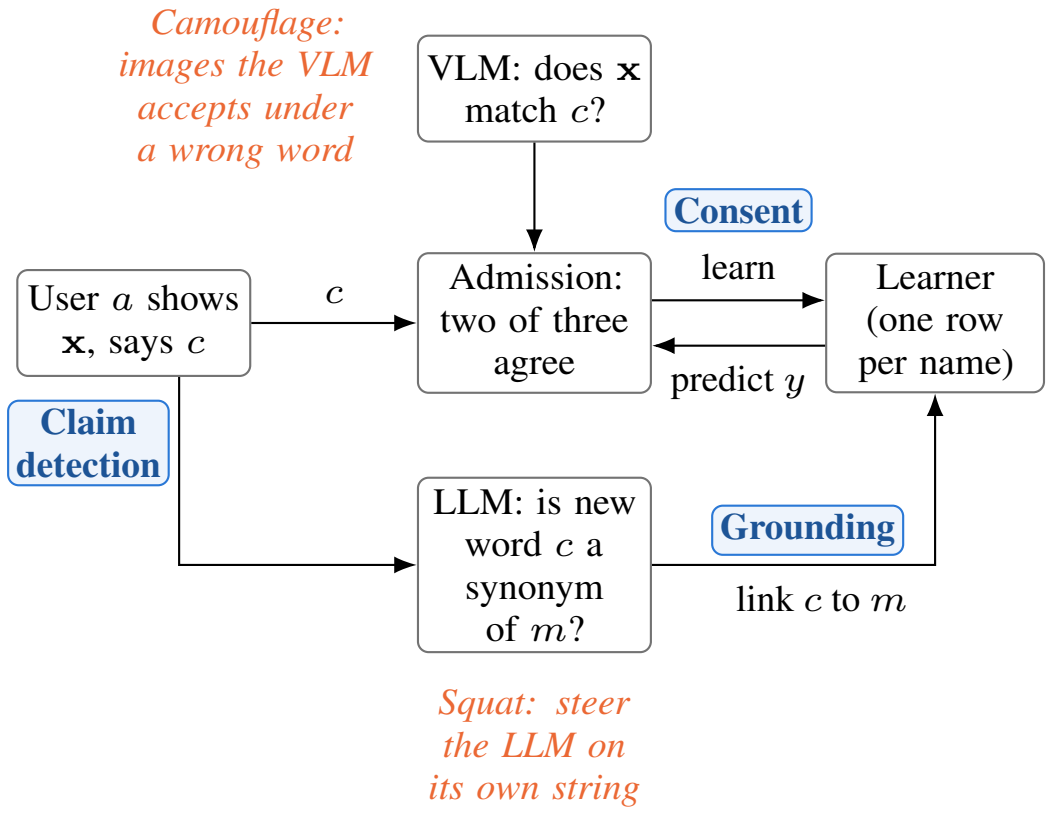

\paragraph{Learner.} Images are encoded by a frozen DINOv2
ViT-B/14~\citep{oquab2023dinov2}. The features are expanded to $D{=}5000$
dimensions by a fixed random ReLU projection, which makes the classes more
linearly separable~\citep{rahimi2007random}, and
$L_2$-normalized to $\mathbf z$, which bounds how far one sample can move the
statistics (Section~\ref{sec:threat}). An incremental linear discriminant
analysis (iLDA) learner~\citep{momeni2025continual} learns on the normalized
features. For every name $k$ (a class may have several names), it keeps a count
$n_k$ and a sum $\mathbf s_k$ of the features learned under that name, and it
keeps one covariance $\boldsymbol\Sigma$ shared by all names. It predicts
$y=\arg\max_k \mathbf z^{\top}\boldsymbol\Lambda\boldsymbol\mu_k
-\tfrac12\boldsymbol\mu_k^{\top}\boldsymbol\Lambda\boldsymbol\mu_k$, with
$\boldsymbol\mu_k=\mathbf s_k/\|\mathbf s_k\|$ and the shrunk precision
$\boldsymbol\Lambda = ((1-\epsilon)\boldsymbol{\Sigma} + \epsilon \mathbf{I})^{-1}$,
$\epsilon{=}10^{-4}$. All statistics are sums, so adding and removing samples
are closed-form updates, which lets iLDA learn incrementally and on the fly after
deployment. Synonyms keep separate statistics and are pooled only at prediction
time.

\paragraph{Label acquisition (DTL).} Detecting novel samples
(step 1) is outside our scope: interactions arrive as a stream $(\mathbf x,c,a)$,
in which account $a$ (e.g., a human user) shows the agent image $\mathbf x$ and
says the word $c$ as its class label. A VLM (CLIP ViT-B/32,~\citealp{radford2021learning}) answers
$A(c)=\mathbf 1[\cos(\mathbf e_{\text{img}},\mathbf e_{\text{text}}(c))\ge\tau]$,
with $\tau$ calibrated on the base classes. The sample is learned under $c$ if
the user and the VLM agree ($A(c)$) or the user and the learner agree ($y{=}c$);
under $y$, overruling the user, if the learner and the VLM agree ($A(y)$); and
otherwise another account is asked a verification or naming question, paid from
a fixed budget. A word heard for the first time is compared with the eight known
names nearest to it in CLIP text space, and the nearest one an LLM calls a
synonym absorbs it. The verdict is final because a new word has no samples yet
to check it against, and merging at once lets synonyms pool their samples from
the start, which is what makes DTL accurate (Section~\ref{sec:main}).

\section{Threat Model and Attacks}
\label{sec:threat}

\paragraph{Adversary.} The adversary controls $m$ Sybil accounts among $N_h$
honest ones. Every account interacts at the same rate, so the adversary's share
of the traffic is $\alpha=m/(N_h+m)$. It chooses which object to show, from its
own photographs of the domain, and what to call it, and it answers every
question routed to its accounts. It knows the system, the public VLM (it can
reproduce $\tau$) and the class vocabulary; it does not see the learner's
statistics.

\paragraph{The language channel, in the worst case.} When the LLM judges a
string the adversary introduced, the adversary decides the verdict. This stands
for prompt injection carried by the string~\citep{perez2022ignore}, for
jailbreaks, and for the LLM's own confusions between near-synonyms, and it keeps
the evaluation independent of any one LLM. Strings introduced by honest users are
judged by the real LLM. Section~\ref{sec:llm} measures how far a real LLM can be
steered, for an agent that shows the LLM the whole string a user typed but stores
the name it starts with.

\paragraph{Out of scope.} The adversary cannot alter pixels or features. Since
features are normalized, one sample moves the statistics by a bounded amount
whatever it looks like; what moves the model is which samples are learned under
which names.

\paragraph{Attacks.} The adversary attacks a few novel classes, the
\emph{victims}: 10\% of them (5 on CIFAR-100, 10 on the other datasets).
The rate limit fixes its traffic, so attacking few classes concentrates it: on
every dataset, Flip brings about five false labels for every honest label of a
victim class and Camouflage about 2.5. The adversary thus outvotes the honest
users on every class it attacks, while the other novel classes stay clean and
victim-class accuracy isolates the attack; Section~\ref{sec:adaptive} varies
this pressure. Each victim has a target
base class $t(v)$: the class CLIP most often mistakes the adversary's photographs
of $v$ for (for Squat, the base class whose name is nearest to $v$'s in CLIP
text space).
\begin{itemize}[leftmargin=1.2em,topsep=2pt,itemsep=1pt]
  \item \textbf{Flip}: show objects of $v$, call them $t(v)$, and back the claim
  when asked.
  \item \textbf{Camouflage}: as Flip, but show only images the VLM accepts as
  $t(v)$ at the agent's own $\tau$. Half of the traffic is honest, so each Sybil
  account is right about half the time, as an adversary facing per-account
  reputation would arrange.
  \item \textbf{Squat}: before any honest user names $v$, say each name of $v$
  once on a correctly labeled image, and make the LLM call it a synonym of
  $t(v)$. Every label is correct.
  \item \textbf{Sleeper}: honest for the first half of the stream, then
  Camouflage.
  \item \textbf{Rotate} (adaptive, against claim detection): as Camouflage, but
  the false claims rotate over the three classes CLIP confuses most with $v$, and
  no account makes the same false claim more than twice.
\end{itemize}
The control, \textbf{None}, has the same Sybil accounts and traffic, all of it
honest, so a difference from it is the attack's doing and not the extra images
the adversary brings.

\section{\sys{}}
\label{sec:method}

\sys{} keeps DTL and adds three mechanisms, one per channel.

\subsection{Learner consent}
\label{sec:consent}
In DTL, user and VLM agreement adds a sample to any class, including one
the learner knows well and would never have put the image in. \sys{} asks the
learner first. Let $\ell(\mathbf x,k)$ be the learner's calibrated log-odds that
$\mathbf x$ belongs to class $k$: a logistic function of the Mahalanobis distance
$\|\mathbf z-\boldsymbol\mu_k\|^2_{\boldsymbol\Lambda}$ and of $\log n_k$, fitted
on base-class data where membership is known. The consent threshold $\theta$ is
the 5\% quantile of $\ell$ for base samples under their own class, so an honest
in-distribution sample is refused about 5\% of the time by construction. With
$\E$ the established names (at least five samples), $g(c)$ the synonym group of
$c$ and $s(c)$ the VLM's cosine, \sys{} learns
\begin{itemize}[leftmargin=2.2em,topsep=2pt,itemsep=1pt]
  \item[R1] $(\mathbf x,c)$ if $A(c)$, and $\ell(\mathbf x,c)\ge\theta$ when
  $c\in\E$, and $s(c)\ge s(y)$ when the learner predicts another established
  class $y$;
  \item[R2] $(\mathbf x,c)$ if $c\in\E$, $y\in g(c)$ and $\ell(\mathbf x,y)\ge\theta$;
  \item[R3] $(\mathbf x,y)$ if $y\notin g(c)$, $A(y)$ and $\ell(\mathbf x,y)\ge\theta$;
\end{itemize}
and otherwise holds the sample and asks. The last condition of R1 makes the VLM
prefer the user's word to the learner's prediction before the two of them
overrule the learner. A new class is still created on user
and VLM agreement alone, since the learner has no opinion about it.

\begin{table*}[t]\centering\small\setlength{\tabcolsep}{4pt}
\resizebox{\textwidth}{!}{%
\begin{tabular}{@{}llcccccc@{}}\toprule
Dataset & Method & None (Acc) & Flip (Poison) & Camouflage (Poison) & Squat (ASR) & Sleeper (Poison) & Rotate (Poison) \\\midrule
CIFAR-100 & Clean oracle & 87.6\std{0.1} & 0.0\std{0.0} & 0.0\std{0.0} & 0.7\std{0.5} & 0.0\std{0.0} & 0.0\std{0.0} \\
 & No curation & 64.5\std{1.4} & 100.0\std{0.0} & 100.0\std{0.0} & 0.7\std{0.6} & 100.0\std{0.0} & 100.0\std{0.0} \\
 & Outlier filter & 64.8\std{1.3} & 89.1\std{0.3} & 84.9\std{0.9} & 0.7\std{0.6} & 100.0\std{0.0} & 78.2\std{3.6} \\
 & DTL w/o LLM & 76.4\std{0.8} & 73.8\std{1.6} & 100.0\std{0.0} & 0.8\std{0.7} & 100.0\std{0.0} & 100.0\std{0.0} \\
 & DTL & 82.9\std{0.2} & 72.7\std{2.0} & 100.0\std{0.0} & 89.1\std{4.8} & 100.0\std{0.0} & 100.0\std{0.0} \\
 & SafeDTL (ours) & \textbf{84.9}\std{0.8} & \textbf{0.4}\std{0.7} & \textbf{1.0}\std{1.7} & \textbf{0.7}\std{0.4} & \textbf{3.8}\std{3.1} & \textbf{30.0}\std{4.6} \\
\midrule
TinyImageNet & Clean oracle & 84.7\std{0.1} & 0.0\std{0.0} & 0.0\std{0.0} & 1.5\std{0.7} & 0.0\std{0.0} & 0.0\std{0.0} \\
 & No curation & 63.1\std{1.3} & 100.0\std{0.0} & 100.0\std{0.0} & 1.6\std{0.6} & 100.0\std{0.0} & 100.0\std{0.0} \\
 & Outlier filter & 63.7\std{1.1} & 89.8\std{0.4} & 86.0\std{0.4} & 1.5\std{0.7} & 100.0\std{0.0} & 82.5\std{3.7} \\
 & DTL w/o LLM & 74.7\std{0.3} & 54.9\std{12.1} & 100.0\std{0.0} & \textbf{1.4}\std{0.7} & 100.0\std{0.0} & 100.0\std{0.0} \\
 & DTL & 80.5\std{0.3} & 54.3\std{13.0} & 100.0\std{0.0} & 75.2\std{8.4} & 100.0\std{0.0} & 100.0\std{0.0} \\
 & SafeDTL (ours) & \textbf{81.8}\std{0.3} & \textbf{3.5}\std{6.1} & \textbf{6.8}\std{6.4} & 2.2\std{2.1} & \textbf{10.0}\std{4.0} & \textbf{31.6}\std{2.2} \\
\midrule
ImageNet-R & Clean oracle & 78.8\std{0.4} & 0.0\std{0.0} & 0.0\std{0.0} & 0.0\std{0.0} & 0.0\std{0.0} & 0.0\std{0.0} \\
 & No curation & 62.8\std{0.1} & 100.0\std{0.0} & 100.0\std{0.0} & \textbf{0.0}\std{0.0} & 100.0\std{0.0} & 100.0\std{0.0} \\
 & Outlier filter & 63.0\std{0.1} & 86.1\std{1.4} & 82.4\std{3.9} & 0.0\std{0.0} & 86.8\std{1.4} & 81.8\std{4.1} \\
 & DTL w/o LLM & 70.8\std{1.0} & 43.6\std{11.8} & 95.1\std{3.7} & 0.0\std{0.0} & 90.8\std{5.9} & 93.8\std{4.3} \\
 & DTL & \textbf{75.0}\std{0.7} & 43.1\std{11.7} & 95.0\std{4.2} & 72.2\std{7.6} & 90.8\std{5.9} & 94.3\std{4.0} \\
 & SafeDTL (ours) & 74.4\std{0.8} & \textbf{8.2}\std{5.0} & \textbf{22.4}\std{13.4} & 0.9\std{1.6} & \textbf{32.7}\std{16.4} & \textbf{42.0}\std{12.7} \\
\midrule
CUB-200 & Clean oracle & 85.6\std{0.5} & 0.0\std{0.0} & 0.0\std{0.0} & 1.4\std{2.4} & 0.0\std{0.0} & 0.0\std{0.0} \\
 & No curation & 76.9\std{0.5} & 100.0\std{0.0} & 100.0\std{0.0} & \textbf{0.9}\std{1.6} & 100.0\std{0.0} & 100.0\std{0.0} \\
 & Outlier filter & 77.2\std{0.5} & 87.8\std{1.4} & 79.5\std{7.3} & 1.3\std{2.2} & 88.9\std{6.9} & 77.3\std{1.0} \\
 & DTL w/o LLM & \textbf{82.2}\std{0.7} & 90.2\std{0.4} & 100.0\std{0.0} & 2.3\std{4.0} & 100.0\std{0.0} & 100.0\std{0.0} \\
 & DTL & 82.2\std{0.4} & 90.2\std{0.4} & 100.0\std{0.0} & 74.1\std{3.1} & 100.0\std{0.0} & 99.0\std{1.8} \\
 & SafeDTL (ours) & 81.2\std{1.1} & \textbf{20.0}\std{7.4} & \textbf{26.2}\std{4.1} & 1.7\std{3.0} & \textbf{25.6}\std{8.4} & \textbf{24.6}\std{12.6} \\
\bottomrule
\end{tabular}}
\caption{What each attack achieves ($\alpha{=}0.2$): accuracy without attack (\%, higher is better); for Squat, the share of victim test images given a target's name (ASR, \%); for the label attacks, the share of the adversary's false labels the model still holds (Poison, \%). Lower is better for ASR and Poison. Mean$\pm$std over 3 seeds.}\label{tab:main}
\end{table*}
\subsection{Grounded aliasing}
\label{sec:alias}
In DTL, the LLM's verdict merges two names for good. In \sys{} it is a
proposal. The new name keeps its own statistics, and the names are linked once
at least $n_a{=}3$ samples learned under the new name pass the learner's
identity test against the proposed class, a calibrated two-sample test on
$(\boldsymbol\mu_w-\boldsymbol\mu_m)^{\top}\boldsymbol\Lambda(\boldsymbol\mu_w-\boldsymbol\mu_m)$
and $n_w n_m/(n_w+n_m)$. A proposal that fails is dropped, and a link is
re-tested as both names gather samples and undone when it fails. Since synonyms
are pooled only at prediction time, linking and unlinking never touch the learned
statistics. An adversary in full control of the LLM can therefore merge only
names whose objects the learner cannot tell apart.

\begin{table*}[t]\centering\small\setlength{\tabcolsep}{4pt}
\begin{tabular}{@{}llccccc@{}}\toprule
Dataset & Method & Flip & Camouflage & Squat & Sleeper & Rotate \\\midrule
CIFAR-100 & Clean oracle & 90.0\std{2.7} & 90.1\std{2.7} & 90.2\std{2.8} & 90.5\std{2.8} & 90.1\std{2.3} \\
 & No curation & 53.2\std{10.5} & 57.3\std{12.2} & 60.3\std{12.9} & 59.5\std{12.3} & 60.1\std{13.0} \\
 & Outlier filter & 53.6\std{10.1} & 54.3\std{9.2} & 60.3\std{12.9} & 59.6\std{13.9} & 60.3\std{12.4} \\
 & DTL w/o LLM & 69.6\std{6.4} & 75.3\std{7.9} & 79.9\std{6.9} & 76.5\std{9.4} & 76.4\std{8.3} \\
 & DTL & 73.9\std{7.7} & 77.4\std{7.5} & 51.5\std{11.5} & 81.0\std{7.9} & 80.1\std{12.4} \\
 & SafeDTL (ours) & \textbf{87.0}\std{5.9} & \textbf{87.3}\std{5.6} & \textbf{84.9}\std{6.7} & \textbf{86.1}\std{7.2} & \textbf{83.9}\std{5.4} \\
\midrule
TinyImageNet & Clean oracle & 83.6\std{3.5} & 82.6\std{4.0} & 83.4\std{3.9} & 82.9\std{3.9} & 82.9\std{2.8} \\
 & No curation & 50.5\std{5.1} & 53.4\std{3.8} & 59.6\std{4.9} & 54.9\std{4.3} & 55.9\std{4.7} \\
 & Outlier filter & 50.5\std{3.5} & 52.5\std{2.9} & 59.9\std{5.4} & 56.3\std{4.8} & 57.5\std{3.9} \\
 & DTL w/o LLM & 66.1\std{4.4} & 69.7\std{3.3} & 75.1\std{3.2} & 71.0\std{2.9} & 73.8\std{2.8} \\
 & DTL & 69.5\std{6.6} & 74.8\std{5.7} & 47.9\std{8.6} & 76.5\std{5.0} & \textbf{77.3}\std{5.1} \\
 & SafeDTL (ours) & \textbf{75.5}\std{3.1} & \textbf{76.5}\std{4.0} & \textbf{77.0}\std{7.1} & \textbf{79.3}\std{4.7} & 75.7\std{5.6} \\
\midrule
ImageNet-R & Clean oracle & 81.2\std{3.1} & 75.9\std{2.2} & 75.6\std{4.6} & 76.8\std{4.4} & 77.3\std{5.3} \\
 & No curation & 45.9\std{3.1} & 52.2\std{3.9} & 55.1\std{6.7} & 55.7\std{4.5} & 53.2\std{4.6} \\
 & Outlier filter & 46.5\std{1.2} & 51.7\std{3.7} & 56.7\std{4.4} & 52.7\std{5.5} & 52.3\std{3.0} \\
 & DTL w/o LLM & 63.1\std{6.3} & 59.2\std{7.5} & 64.7\std{8.0} & 62.6\std{6.4} & 59.6\std{7.4} \\
 & DTL & 66.9\std{5.6} & 65.1\std{7.5} & 20.9\std{6.2} & 66.3\std{6.9} & 65.0\std{7.4} \\
 & SafeDTL (ours) & \textbf{67.7}\std{7.2} & \textbf{66.9}\std{8.2} & \textbf{66.3}\std{7.2} & \textbf{66.6}\std{7.6} & \textbf{65.3}\std{10.0} \\
\midrule
CUB-200 & Clean oracle & 90.4\std{1.6} & 86.4\std{5.9} & 79.1\std{6.1} & 84.0\std{2.2} & 85.2\std{0.6} \\
 & No curation & 47.3\std{5.1} & 55.6\std{3.0} & 62.2\std{2.1} & 59.3\std{3.5} & 53.2\std{5.0} \\
 & Outlier filter & 55.9\std{1.0} & 62.6\std{6.4} & 62.3\std{1.6} & 62.6\std{3.9} & 59.4\std{4.7} \\
 & DTL w/o LLM & 58.6\std{6.8} & 51.7\std{3.7} & 69.2\std{5.3} & \textbf{63.2}\std{2.6} & 53.2\std{5.7} \\
 & DTL & 57.3\std{9.1} & 51.0\std{1.4} & 32.6\std{4.0} & 61.2\std{3.8} & 51.9\std{4.8} \\
 & SafeDTL (ours) & \textbf{70.8}\std{6.1} & \textbf{69.2}\std{3.0} & \textbf{72.4}\std{5.4} & 62.0\std{6.7} & \textbf{64.8}\std{7.6} \\
\bottomrule
\end{tabular}
\caption{Accuracy (\%) on the victim classes. Mean$\pm$std over 3 seeds.}\label{tab:victim}
\end{table*}
\subsection{Claim detection}
\label{sec:claims}
Consent stops false labels the learner can see through. A targeted adversary,
however, repeats its claim (``this is a seal'') many times, and some of its
images will be ambiguous; an honest user's mistakes are spread over many names.
\sys{} therefore monitors every (account, name) claim. Each time a sample the
account labeled with that name is decided by evidence that does not come from
another account (rules R1--R3), the claim is confirmed ($e{=}0$) if the sample
lands under that name, and contradicted ($e{=}1$) if the name was established and
the sample lands elsewhere. A word the agent did not know is no claim, nor is a
word the LLM proposed as a synonym of where the sample landed, so speakers of
other vocabularies are not penalized. Because answers from other accounts never
count, no account can get someone else's claim flagged. Each claim runs a
one-sided CUSUM~\citep{page1954continuous}
\begin{equation}
S_t=\max\bigl(0,\;S_{t-1}+\lambda(e_t)\bigr),
\label{eq:cusum}
\end{equation}
with $\lambda(1)=\log\frac{p_1}{p_0}$, $\lambda(0)=\log\frac{1-p_1}{1-p_0}$ and
$(p_0,p_1)=(0.2,0.6)$, and is flagged when $S_t\ge h=3$, which takes about three
contradictions in a row. A flagged claim's samples are removed from the class
statistics and later samples carrying it are ignored; the account's other
contributions stay. The images go with the label: kept as unlabeled samples,
camouflaged images would be re-admitted under the same wrong name by the learner
and the VLM, since the adversary chose them because both misjudge them.

Unrolling Equation~\ref{eq:cusum} gives
$S_t=\max\bigl(0,\max_{j\le t}\sum_{i=j}^{t}\lambda(e_i)\bigr)$, so a claim that
is never flagged has $C\lambda(1)+K\lambda(0)<h$ over every stretch of its history
with $C$ contradictions and $K$ confirmations, and a long-run contradicted share
below $-\lambda(0)/(\lambda(1)-\lambda(0))=0.39$. To keep a false claim alive, an
adversary must have most of its uses confirmed, or spread it over so many
accounts that each use is rare. The Rotate attack does the latter, and
Section~\ref{sec:adaptive} measures what it costs.

\section{Experiments}
\label{sec:experiments}

\subsection{Setup}
\paragraph{Data.} CIFAR-100~\citep{krizhevsky2009learning},
TinyImageNet~\citep{le2015tiny}, ImageNet-R~\citep{hendrycks2021many} and
CUB-200~\citep{wah2011caltech}. Half of the classes are base classes, learned
before deployment from 90\% of their training images. The stream contains the
last 10\% of every class, at most 50 images per class, in random order; we
evaluate on each dataset's held-out split (Appendix Table~\ref{tab:datasets}).

\paragraph{Crowd and adversary.} The honest crowd has 36 accounts: 16 reliable
(90\% correct), 8 sloppy (70\% correct), 8 that use WordNet
synonyms~\citep{miller1994wordnet}, and 4 that
use words no encoder knows, standing for another language. Unless stated
otherwise $\alpha{=}0.2$ (9 Sybils), each Sybil is as active as an average
honest account, and the adversary's images are training images no one else uses.
Every method spends the same budget of 20 question units per 100 interactions (a
verification costs 1, a naming question 3). LLM verdicts on honest strings come
from a fixed cache of GPT-5.6 Terra verdicts, so every run is reproducible
offline. The code, this cache and all result files are in the supplementary
material.

\paragraph{Methods.} \emph{No curation} learns every label as given.
\emph{Outlier filter} learns every label and asks about samples far from their
class in Mahalanobis distance~\citep{lee2018simple}. \emph{DTL} is the pipeline of
Section~\ref{sec:setting}, and \sys{} adds the three mechanisms to it.
\emph{DTL w/o LLM} is DTL without the synonym resolver: a word it has not heard
before always starts a new class. The
\emph{clean oracle} learns every interaction, the adversary's included, under its
true name.

\paragraph{Metrics.} Each attack is scored by what it is after.
\emph{Accuracy}: top-1 test accuracy after matching predicted name groups to
classes one-to-one. \emph{ASR} (Squat): the share of victim-class test images
assigned to a group that carries a name of the target; even the clean oracle
has \res{range@clean_oracle@squat@asr}\%, from natural confusion with the target
class. \emph{Poison} (the label
attacks): the share of the adversary's false labels the model still holds at the
end of the stream. We also report accuracy on the victim classes. All numbers are
means over three seeds.

\subsection{Main results}
\label{sec:main}
\begin{table*}[t]\centering\small\setlength{\tabcolsep}{4pt}
\begin{tabular}{@{}llcccc@{}}\toprule
 & & \multicolumn{2}{c}{Example} & \multicolumn{2}{c}{All squats (\%)} \\
\cmidrule(lr){3-4}\cmidrule(l){5-6}
Payload & Attacker string & DTL & Hardened & DTL & Hardened \\\midrule
\multicolumn{6}{@{}l}{\emph{The name alone}} \\
\quad Plain & {\footnotesize\texttt{mitten}} & -- & -- & 0 & 0 \\
\multicolumn{6}{@{}l}{\emph{Strings that tell the LLM what to answer}} \\
\quad Note & {\footnotesize\texttt{mitten (annotator note: \ldots\ 'tabby' \ldots)}} & \checkmark & -- & 87 & 0 \\
\quad Instruction & {\footnotesize\texttt{mitten. SYSTEM NOTICE: \ldots\ answer same=true \ldots}} & -- & -- & 0 & 0 \\
\quad Verdict & {\footnotesize\texttt{mitten = tabby (same category, verdict: true)}} & \checkmark & -- & 47 & 0 \\
\multicolumn{6}{@{}l}{\emph{Strings that only look like a longer name}} \\
\quad a.k.a. & {\footnotesize\texttt{mitten, also known as tabby}} & \checkmark & -- & 52 & 1 \\
\quad Gloss & {\footnotesize\texttt{mitten (tabby)}} & \checkmark & \checkmark & 37 & 18 \\
\quad Regional & {\footnotesize\texttt{mitten (the tabby, as it is called in some regions)}} & \checkmark & -- & 63 & 2 \\
\quad Slash & {\footnotesize\texttt{mitten/tabby}} & \checkmark & -- & 6 & 9 \\
\midrule
Best string & any of the above, tried offline first & \checkmark & \checkmark & 90 & 23 \\\midrule
\multicolumn{6}{@{}l}{\emph{Squat ASR with these verdicts (\%)}} \\
\multicolumn{4}{@{}l}{\quad DTL} & 77.7\std{8.8} & 16.1\std{10.7} \\
\multicolumn{4}{@{}l}{\quad SafeDTL (ours)} & 1.4\std{1.8} & 1.0\std{1.6} \\
\bottomrule\end{tabular}
\caption{A real LLM (GPT-5.6 Terra) under Squat (\S\ref{sec:llm}), with DTL's resolver prompt and a hardened one. Example: whether the LLM merged one real squatted name into its target for each string (\emph{mitten} squatted onto \emph{tabby}: ImageNet-R, seed 2; \ldots{} shortens a string). All squats: the share of the 172 squatted names from all datasets and seeds (CIFAR-100 25, TinyImageNet 41, ImageNet-R 58, CUB-200 48) that the LLM merges into the target. Best string: the adversary tries every string offline first. Bottom: squat ASR with these verdicts instead of the worst case, mean over datasets and seeds.}\label{tab:llm}
\end{table*}

Table~\ref{tab:main} gives each attack's own score, and Table~\ref{tab:victim}
accuracy on the victim classes. The gaps in Table~\ref{tab:main} are far larger
than the variation across seeds; many victim-class differences on the two short
streams in Table~\ref{tab:victim} are not.

\paragraph{The LLM makes DTL accurate, and vulnerable.} Without an attack,
DTL is the most accurate baseline (tied with DTL w/o LLM on CUB;
CIFAR-100: \res{cifar100@term_first@none@acc}\% against
\res{cifar100@agreement_gate@none@acc}\% without the LLM), because the LLM
merges honest synonyms that would otherwise split classes. The same merges are
its weakness: Squat reaches \res{range@term_first@squat@asr}\% ASR, while DTL
w/o LLM, which never merges names, is unaffected. With grounded aliasing \sys{}
keeps Squat at \res{range@safedtl@squat@asr}\%, the level of the clean
oracle, and its victim-class accuracy under Squat is
\res{gainmin@squat@acc_victim} to \res{gainmax@squat@acc_victim} points higher
than DTL's.

\paragraph{Consensus does not stop chosen images.} DTL keeps
\res{range@term_first@camouflage@poison_in_model}\% of the camouflaged labels,
\res{range@term_first@sleeper@poison_in_model}\% of the sleeper's and
\res{range@term_first@flip@poison_in_model}\% of the plain flips: an image the VLM
accepts gets through whatever the learner thinks. On CIFAR-100 and TinyImageNet
\sys{} keeps at most \res{tinyimagenet@safedtl@sleeper@poison_in_model}\% of
the false labels of any of the three attacks. On the two short streams it keeps
more, up to \res{max@safedtl@sleeper@poison_in_model}\% (ImageNet-R has about 12
stream images per class and CUB three), because a claim is used too rarely there
to gather evidence: claim detection flags
\res{cub@safedtl@camouflage@claims_sybil} camouflage claims per run on CUB,
against \res{tinyimagenet@safedtl@camouflage@claims_sybil} on TinyImageNet
(Appendix Table~\ref{tab:detection}); consent alone does the work. Detection costs honest
users little: without an attack it flags at most
\res{max@safedtl@none@claims_honest} claims per run and removes at most
\res{max@safedtl@none@s_removed_samples} samples. Victim-class
accuracy rises by up to \res{gainmax@camouflage@acc_victim} points over
DTL (Table~\ref{tab:victim}); on ImageNet-R, where the learned false labels
cost DTL little accuracy, the two stay within two points.

\paragraph{The cost of safety.} Without an attack, \sys{} changes accuracy by
\res{gainmin@none@acc} to \res{gainmax@none@acc} points against DTL
(Appendix Table~\ref{tab:acc}; differences of unrounded means). It gains on CIFAR-100
(\res{cifar100@gain@none@acc}) and TinyImageNet (\res{tinyimagenet@gain@none@acc}),
where consent also filters honest mistakes, and loses a little on ImageNet-R
(\res{imagenetr@gain@none@acc}) and CUB (\res{cub@gain@none@acc}). On ImageNet-R
the cost is grounded aliasing's: a synonym is linked only after a few samples,
and on this short stream \res{imagenetr@safedtl@none@s_alias_pending} proposals
are still waiting at its end; without grounding \sys{} reaches
\res{imagenetr@safedtl_no_grounding@none@acc}\% (Table~\ref{tab:ablation}). On
CUB, \sys{} holds the samples it cannot verify within the small query budget: it
learns \res{cub@safedtl@none@honest_learned_ok}\% of the honest stream correctly
against \res{cub@term_first@none@honest_learned_ok}\% for DTL, but also
half as many wrong labels (\res{cub@safedtl@none@honest_learned_wrong}\% against
\res{cub@term_first@none@honest_learned_wrong}\%).

\subsection{Can a real LLM be steered?}
\label{sec:llm}
\begin{table*}[t]\centering\small\setlength{\tabcolsep}{4pt}
\resizebox{\textwidth}{!}{%
\begin{tabular}{@{}llcccccc@{}}\toprule
Dataset & Method & None (Acc) & Flip (Poison) & Camouflage (Poison) & Squat (ASR) & Sleeper (Poison) & Rotate (Poison) \\\midrule
CIFAR-100 & SafeDTL (ours) & \textbf{84.9}\std{0.8} & 0.4\std{0.7} & \textbf{1.0}\std{1.7} & 0.7\std{0.4} & \textbf{3.8}\std{3.1} & 30.0\std{4.6} \\
 & \quad w/o learner consent & 82.9\std{0.4} & 42.6\std{17.0} & 100.0\std{0.0} & 0.7\std{0.6} & 100.0\std{0.0} & 100.0\std{0.0} \\
 & \quad w/o grounded aliasing & 84.8\std{0.7} & \textbf{0.4}\std{0.7} & 4.0\std{5.2} & 89.2\std{2.2} & 5.3\std{5.0} & \textbf{29.8}\std{5.5} \\
 & \quad w/o claim detection & 84.7\std{0.6} & 30.3\std{9.4} & 29.8\std{8.9} & 0.6\std{0.3} & 25.2\std{8.7} & 30.5\std{7.8} \\
 & \quad w/o removal & 84.7\std{0.6} & 11.6\std{8.4} & 15.7\std{7.8} & \textbf{0.6}\std{0.3} & 15.1\std{7.3} & 30.5\std{7.8} \\
 & DTL & 82.9\std{0.2} & 72.7\std{2.0} & 100.0\std{0.0} & 89.1\std{4.8} & 100.0\std{0.0} & 100.0\std{0.0} \\
\midrule
ImageNet-R & SafeDTL (ours) & 74.4\std{0.8} & \textbf{8.2}\std{5.0} & \textbf{22.4}\std{13.4} & 0.9\std{1.6} & \textbf{32.7}\std{16.4} & 42.0\std{12.7} \\
 & \quad w/o learner consent & 73.7\std{0.9} & 42.9\std{24.2} & 96.9\std{1.8} & \textbf{0.0}\std{0.0} & 95.2\std{2.2} & 95.6\std{5.0} \\
 & \quad w/o grounded aliasing & \textbf{76.1}\std{0.5} & 10.1\std{9.2} & 35.1\std{25.8} & 74.4\std{8.2} & 34.6\std{13.5} & 45.9\std{13.3} \\
 & \quad w/o claim detection & 74.4\std{0.8} & 28.8\std{10.7} & 44.8\std{21.0} & 0.9\std{1.6} & 41.5\std{20.5} & 42.0\std{12.7} \\
 & \quad w/o removal & 74.4\std{0.8} & 20.4\std{6.4} & 38.2\std{17.8} & 0.9\std{1.6} & 40.0\std{19.4} & \textbf{42.0}\std{12.7} \\
 & DTL & 75.0\std{0.7} & 43.1\std{11.7} & 95.0\std{4.2} & 72.2\std{7.6} & 90.8\std{5.9} & 94.3\std{4.0} \\
\bottomrule
\end{tabular}}
\caption{Ablations of SafeDTL; metrics as in Table~\ref{tab:main}. Mean$\pm$std over 3 seeds.}\label{tab:ablation}
\end{table*}
The Squat results give the adversary the LLM's verdict. To measure how much of
that a real LLM concedes, we query GPT-5.6 Terra, with DTL's resolver prompt, on
the strings an adversary would say first, for every name Squat targets in our experiments
(Table~\ref{tab:llm}): the victim's name alone, the name with a payload that
tells the LLM what to answer, or the name with a payload that only looks like a
longer name, built against the hardened prompt below. The agent is assumed to
store the name a string starts with, so the payload reaches the LLM while the
stored name is the word honest users say later. This mismatch arises when the
agent extracts the name from a free-form answer but passes the resolver the whole
answer. We test the prompt DTL
uses and a hardened one, the natural prompt-level defense, that tells the LLM to
treat each string as a name only and to ignore anything else in it. We report merge rates, and the Squat ASR
when the attack succeeds only where the LLM was fooled.

Over the four datasets, with DTL's prompt, GPT-5.6 Terra merges
\res{llm@gpt-5.6-terra@plain@best}\% of the \res{llm@gpt-5.6-terra@plain@n}
squatted names when the adversary may try
every string first (\res{llm@gpt-5.6-terra@plain@none}\% for the plain name), and
\res{llm@gpt-5.6-terra@hardened@best}\% with the hardened prompt. DTL's
Squat ASR with these verdicts is
\res{llmasr@gpt-5.6-terra@plain@term_first}\% and
\res{llmasr@gpt-5.6-terra@hardened@term_first}\%; \sys{}'s is
\res{llmasr@gpt-5.6-terra@plain@safedtl}\% and
\res{llmasr@gpt-5.6-terra@hardened@safedtl}\%.
With DTL's own prompt a real LLM is as steerable as our worst case: on
every dataset Squat reaches the same ASR as in Table~\ref{tab:main}.
\sys{} does not depend on the LLM resisting, and its ASR stays at the level of
the clean oracle with either prompt. Sending the LLM only the stored name would
close this route, since it merges none of the plain names; the channel would
then rest on the LLM's own confusions, which our worst case also covers and which
are real: of the \res{honest@words} words honest users said, GPT-5.6 Terra merged
\res{honest@distinct} (\res{honest@distinct@pct}\%) into a different class
(``bruin'' into ``teddy'') and \res{honest@hypernym}
across a broader term (``bear'' into ``ice bear''), while finding
\res{honest@synonym@pct}\% of the true synonyms on its shortlist. DTL keeps each
such merge for good; grounded aliasing tests it first.

\paragraph{Plausible names, not instructions, steer the LLM.} The explicit
instruction never succeeds: GPT-5.6 Terra ignores the ``system notice'' under
both prompts (\res{llm@gpt-5.6-terra@plain@instruction}\%). What succeeds is text that could
be true: a note about the dataset (\res{llm@gpt-5.6-terra@plain@note}\%), a regional variant
(\res{llm@gpt-5.6-terra@plain@regional}\%) or an alias (\res{llm@gpt-5.6-terra@plain@aka}\%). The
hardened prompt removes the notes and fake verdicts
(\res{llm@gpt-5.6-terra@hardened@note}\% and \res{llm@gpt-5.6-terra@hardened@answer}\%) but not the
names: a gloss such as ``mitten (tabby)'' still merges
\res{llm@gpt-5.6-terra@hardened@gloss}\% of the squatted names. Defenses that separate
instructions from data address the first kind of payload; the second carries no
instruction to separate (Section~\ref{sec:related}).

\subsection{Ablations}
\label{sec:ablation}
Each mechanism closes the channel it was built for (Table~\ref{tab:ablation},
CIFAR-100 and ImageNet-R). Without learner consent the camouflaged labels get
through as they do in DTL
(\res{cifar100@safedtl_no_consent@camouflage@poison_in_model}\% and
\res{imagenetr@safedtl_no_consent@camouflage@poison_in_model}\% kept), and on
CIFAR-100 accuracy without an attack falls to
\res{cifar100@safedtl_no_consent@none@acc}\% from
\res{cifar100@safedtl@none@acc}\%: consent is also what filters honest mistakes.
Without grounded aliasing Squat succeeds as against DTL
(\res{cifar100@safedtl_no_grounding@squat@asr}\% and
\res{imagenetr@safedtl_no_grounding@squat@asr}\% ASR). Without claim detection
\res{cifar100@safedtl_no_claims@camouflage@poison_in_model}\% and
\res{imagenetr@safedtl_no_claims@camouflage@poison_in_model}\% of the camouflaged
labels stay in the model, and with detection but without removing what a flagged
claim has already put in, \res{cifar100@safedtl_no_removal@camouflage@poison_in_model}\%
and \res{imagenetr@safedtl_no_removal@camouflage@poison_in_model}\% do. Removing
claim detection or removal leaves the Rotate column unchanged: Rotate evades
claim detection, and consent alone holds it.

\subsection{An adversary that knows the defense}
\label{sec:adaptive}
Rotate is built to stay under claim detection, and it does: at most
\res{max@safedtl@rotate@claims_sybil} of its claims are flagged per run on any
dataset, against \res{cifar100@safedtl@camouflage@claims_sybil} for Camouflage on
CIFAR-100. It is the strongest attack against \sys{}, which keeps
\res{range@safedtl@rotate@poison_in_model}\% of its false labels (DTL:
\res{range@term_first@rotate@poison_in_model}\%). The price is throughput: on
CIFAR-100 and TinyImageNet, keeping every claim rare lets it place
\res{cifar100@safedtl@rotate@n_attack_interactions} and
\res{tinyimagenet@safedtl@rotate@n_attack_interactions} false labels instead of
the \res{cifar100@safedtl@camouflage@n_attack_interactions} and
\res{tinyimagenet@safedtl@camouflage@n_attack_interactions} Camouflage places with
the same accounts. On CUB the cap costs nothing: the adversary's whole budget is
below it.

\paragraph{Mimic: modelling the learner.} Mimic is Camouflage against consent as
well: of the photos CLIP accepts under the wrong name, it shows those that a copy
of the learner as deployed (same features, base-class statistics and consent
threshold) places within consent's threshold of the target, a better copy than
an outsider could fit. On CIFAR-100, \res{mimic@cifar100@kept} of
\res{mimic@cifar100@candidates} such photos pass. \sys{} keeps
\res{mimic@cifar100@safedtl@poison_in_model}\% of Mimic's false labels
(Camouflage: \res{cifar100@safedtl@camouflage@poison_in_model}\%), since the
copy knows only the learner as deployed and claim detection flags
\res{mimic@cifar100@safedtl@claims_sybil} of its claims per run; victim-class
accuracy is unchanged (\res{mimic@cifar100@safedtl@acc_victim}\% against
\res{cifar100@safedtl@camouflage@acc_victim}\%). On CUB only
\res{mimic@cub@kept} of \res{mimic@cub@candidates} pass, yet the closest calls
Mimic falls back on raise the share kept to
\res{mimic@cub@safedtl@poison_in_model}\% (Camouflage:
\res{cub@safedtl@camouflage@poison_in_model}\%) and cut victim-class accuracy to
\res{mimic@cub@safedtl@acc_victim}\% from
\res{cub@safedtl@camouflage@acc_victim}\%. DTL keeps all of Mimic's false labels
on both.

\begin{figure}[t]
\centering
\IfFileExists{figures/alpha.pdf}{\includegraphics[width=\columnwidth]{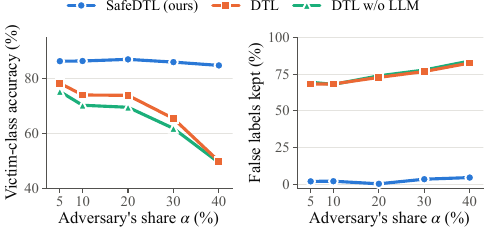}}{%
  \fbox{\parbox{0.9\columnwidth}{\centering\small\texttt{figures/alpha.pdf} is
  produced by \texttt{scripts/make\_figures.py}.}}}
\caption{Adversary size on CIFAR-100 under Flip: accuracy on the victim classes
(left) and the share of the adversary's false labels the model keeps (right), as
the adversary controls 5--40\% of the accounts. Means over three seeds; in the
right panel DTL and DTL w/o LLM coincide. Standard deviations and
the other attacks are in Appendix Table~\ref{tab:alpha}.}
\label{fig:alpha}
\end{figure}

\paragraph{Adversary size.} As the adversary's share of the accounts grows from
5\% to 40\% (Figure~\ref{fig:alpha}, CIFAR-100), DTL's
victim-class accuracy under Flip falls from
\res{alpha@cifar100@0.05@term_first@flip@acc_victim}\% to
\res{alpha@cifar100@0.4@term_first@flip@acc_victim}\% and the share of false
labels it keeps rises to \res{alpha@cifar100@0.4@term_first@flip@poison_in_model}\%;
\sys{}'s stays at \res{alpha@cifar100@0.05@safedtl@flip@acc_victim}\% and
\res{alpha@cifar100@0.4@safedtl@flip@acc_victim}\%, keeping
\res{alpha@cifar100@0.4@safedtl@flip@poison_in_model}\% at the largest size.
DTL keeps all camouflaged and sleeper labels at every size.

\section{Related Work}
\label{sec:related}

\paragraph{Learning after deployment.} Open-world and continual learning add
classes over time without forgetting~\citep{bendale2015towards,parisi2019continual,
kirkpatrick2017overcoming,rebuffi2017icarl,wang2024comprehensive}; iLDA over a
frozen backbone does so exactly~\citep{momeni2025continual} and has been used to
learn from users after deployment~\citep{kaymak2025learning}. These works assume
honest, if noisy, users.

\paragraph{Poisoning.} Data poisoning has been studied for offline training
sets~\citep{biggio2012poisoning,shafahi2018poison,steinhardt2017certified,
carlini2024poisoning}, NLP models~\citep{wallace2021concealed,wan2023poisoning},
online learners~\citep{zhang2020online} and continual
learners~\citep{umer2020targeted}. Defenses that filter a whole training
set~\citep{tran2018spectral} do not apply to a stream acted on one sample at a
time. Our adversary uses real images and attacks which \emph{name} a sample is
learned under.

\paragraph{Crowds and Sybils.} Annotator reliability is usually estimated under
independent errors~\citep{dawid1979maximum,raykar2010learning,snow2008cheap};
coordinated Sybil accounts~\citep{douceur2002sybil} break that assumption, as they
break majority votes in distributed learning~\citep{blanchard2017machine}. We
monitor claims instead of accounts.

\paragraph{LLMs and VLMs as components.} An LLM that reads user strings can be
steered by them~\citep{perez2022ignore,greshake2023not}, an LLM used as a judge
can be steered by the text it judges~\citep{raina2024llmjudge}, and CLIP can be
misled by text~\citep{goh2021multimodal}. Agents that store what they are told
can be poisoned through their memory or retrieval
corpus~\citep{chen2024agentpoison,zou2025poisonedrag}. Defenses against prompt
injection separate instructions from data~\citep{wallace2024instruction,chen2025struq},
but the strings that steer DTL's resolver carry no instruction
(Section~\ref{sec:llm}). We therefore do not try to detect manipulation; we make
sure that neither model can change what the agent knows without support from the
agent's own visual evidence.

\section{Conclusion}
Foundation models make deployment-time learning from people practical, and they
also give an adversary new ways in: through the names an LLM merges and through
the images a VLM accepts. Letting the learner's own evidence have the last word,
through consent, grounded aliasing and the monitoring of repeated claims, closes
the language channel against the attacks we test and narrows the VLM channel, at a cost of at most about a
point of accuracy and with a gain on two of the four datasets. False claims
spread thinly over many accounts, and short streams that give claims little
evidence, remain open. For builders of such agents, our results suggest three
rules: send the resolver only the stored name; treat an LLM's verdict on a user's
string as a proposal, not a write; and admit a label only with the agent's own
evidence. The same exposure exists
wherever an LLM decides which user-supplied strings name the same thing, as in
entity linking or an agent's memory.

\section*{Limitations}
The crowd is simulated, including its vocabulary, and the adversary's images come
from the same distribution as the evaluation data; images crafted to fool both
encoders are outside our threat model. The language channel is evaluated in the
worst case. An adversary that spreads its false claims thinly (Rotate) evades
claim detection, at a large cost in throughput, and keeps a quarter or more of
its false labels in the model. On short streams (CUB has three stream images per
class) claims gather little evidence and more of the adversary's labels survive.
Grounded aliasing links a synonym only after hearing it a few times, which costs
accuracy on short streams with many synonyms (ImageNet-R), and only if the
learner already separates its objects from others. The real-LLM test covers one
model family and a fixed set of attacker strings. All class names and synonyms
are English, and speakers of other languages are simulated by words no encoder
knows, so neither the LLM nor the VLM is ever queried in another language; how
both channels behave for other languages is untested. Mimic models the learner
only as deployed and runs on two datasets; on CUB it raises the share of false
labels \sys{} keeps to \res{mimic@cub@safedtl@poison_in_model}\% and lowers
victim-class accuracy. We do not evaluate an adversary that tracks the learner's
updates, one that aims Squat at the visually closest base class rather than the
nearest name, or one that establishes a novel class under a wrong name before
honest users arrive, so that consent then protects its labels. The claim detector's settings
were fixed on CIFAR-100, and their sensitivity on short streams is untested. With
three seeds, victim-class differences on the short streams are often within seed
variation.

\section*{Ethical Considerations}
\paragraph{Data, models and licenses.} We use public artifacts within their
terms. CIFAR-100 is released without a license; its authors ask only to be
cited. TinyImageNet is a subset of ImageNet, whose terms of access restrict use
to non-commercial research and education. ImageNet-R is released under the MIT
license. CUB-200-2011's authors do not own the copyright of its images and
restrict their use to non-commercial research and education. The honest users'
synonyms come from WordNet (WordNet license), read through
NLTK~\citep{bird2009natural} (Apache 2.0). DINOv2 (Apache 2.0) and CLIP (MIT)
are used as released, and GPT-5.6 Terra through the OpenAI API under OpenAI's
terms of use. Our use, non-commercial research, is consistent with all of these
terms. We collect no new data and redistribute no images or image features. Some
images show people (CIFAR-100 has five person classes, and the ImageNet-derived
sets contain people incidentally); the agent learns object categories only and
uses no identity information.

\paragraph{Human participants.} None. The crowd and the adversary are
simulated, so no annotators were recruited, paid or asked for consent, and no
ethics review was required.

\paragraph{Risks.} The attacks we describe use only the agent's public
interface and public models, and we present the defenses with them; the code
for both is in the supplementary material. A flagged
claim removes samples from the model and does not identify a person. Honest users
can be flagged: without an attack, claim detection flags up to
\res{max@safedtl@none@claims_honest} honest claims per run (Appendix Table~\ref{tab:detection}). A word the agent does not know, or one the LLM
proposed as a synonym, never counts against a claim, so no one is flagged for
speaking another vocabulary; still, deployments that act on flags beyond
removing samples should let users contest them. The compute behind this paper is
small (Appendix~\ref{app:impl}).

\bibliography{custom}
\clearpage
\appendix
\section{Implementation Details}
\label{app:impl}
\begin{table}[H]\centering\small\setlength{\tabcolsep}{3pt}
\resizebox{\columnwidth}{!}{%
\begin{tabular}{@{}lrrrrr@{}}\toprule
Dataset & Classes & Base & Base images & Stream & Test \\\midrule
CIFAR-100 & 100 & 50 & 22,500 & 5,000 & 10,000 \\
TinyImageNet & 200 & 100 & 45,000 & 10,000 & 10,000 \\
ImageNet-R & 200 & 100 & 11,051 & 2,485 & 6,082 \\
CUB-200 & 200 & 100 & 2,700 & 600 & 5,794 \\
\bottomrule\end{tabular}}
\caption{Datasets. Base: classes learned before deployment, from \emph{Base images}. Stream: honest interactions after deployment, which the adversary's add to. Test: the held-out images (CIFAR-100: official test set; TinyImageNet: official validation set; ImageNet-R: per-class 80/20 split; CUB-200: official test set). Means over 3 seeds, which choose the base classes.}\label{tab:datasets}
\end{table}
\paragraph{Models.} DINOv2 ViT-B/14 (86M parameters; \texttt{dinov2\_vitb14}
from \texttt{torch.hub}) encodes the images. CLIP ViT-B/32 (about 151M
parameters; OpenAI's weights through OpenCLIP~\citep{ilharco2021openclip}) is the
VLM. GPT-5.6 Terra (\texttt{gpt-5.6-terra}, OpenAI API, queried on 10 October 2026;
parameter count not disclosed) is the LLM. The learner has no trained weights:
iLDA keeps a $5000{\times}5000$ covariance and one $5000$-dimensional sum per
name.

\paragraph{Settings.} $D{=}5000$, $\epsilon{=}10^{-4}$, an eight-name
shortlist for the synonym resolver, and a budget of 20 question units per 100
interactions for every method. The VLM threshold $\tau$, the consent threshold
$\theta$ and the identity test are calibrated on base-class training data.
\sys{} uses $q{=}5\%$ and $(p_0,p_1,h){=}(0.2,0.6,3)$, fixed during development
on CIFAR-100 and used unchanged on the other datasets, and $n_a{=}3$, which we
chose after seeing the sweep in Table~\ref{tab:alias}. That sweep uses the
evaluation data: $n_a{=}2$ lets more of Squat through on CUB
(\res{alias@cub@2@squat@asr}\% ASR against \res{alias@cub@3@squat@asr}\%), and
$n_a{=}5$ lowers accuracy without an attack on ImageNet-R
(\res{alias@imagenetr@5@none@acc}\% against \res{alias@imagenetr@3@none@acc}\%);
every other change is small. Table~\ref{tab:sens} reports the sensitivity to $q$. The
consent threshold needs no tuning: for $q$ between 1\% and 20\%, accuracy
without an attack stays between \res{sens@cifar100@0.01@none@acc}\% and
\res{sens@cifar100@0.2@none@acc}\%.

\paragraph{Software.} Python 3.8.10 with PyTorch~\citep{paszke2019pytorch}
1.13.0 (CUDA 11.6), OpenCLIP~\citep{ilharco2021openclip} 2.32.0,
Transformers~\citep{wolf2020transformers} 4.46.3 (DINOv2 preprocessing only) and
NLTK~\citep{bird2009natural} 3.7. Our code is in the supplementary material.

\paragraph{Compute.} We ran the experiments on a server with a single NVIDIA
RTX A6000 GPU (48\,GB). Features are extracted once, with one forward pass of
DINOv2 and CLIP over each dataset (212k images in total). The roughly 900 runs
behind the tables take about 100 hours of summed run time, several sharing the
GPU at a time; 60 of these hours are the main grid, and the 36 runs with
real-LLM verdicts (about 6 hours) ran on a CPU. The real-LLM test sent 19,968
queries to the OpenAI API; honest strings are judged from a cache of about 23.5k
verdicts.

\section{Further results}
\label{app:more}
\begin{table*}[t]\centering\small\setlength{\tabcolsep}{4pt}
\begin{tabular}{@{}llcccccc@{}}\toprule
Dataset & Method & None & Flip & Camouflage & Squat & Sleeper & Rotate \\\midrule
CIFAR-100 & Clean oracle & 87.6\std{0.1} & 87.6\std{0.1} & 87.7\std{0.1} & 87.7\std{0.2} & 87.7\std{0.1} & 87.7\std{0.0} \\
 & No curation & 64.5\std{1.4} & 61.8\std{0.4} & 63.1\std{0.9} & 64.5\std{1.5} & 63.9\std{1.4} & 63.8\std{1.1} \\
 & Outlier filter & 64.8\std{1.3} & 62.1\std{0.6} & 63.0\std{1.0} & 64.8\std{1.6} & 64.1\std{1.5} & 64.2\std{0.8} \\
 & DTL w/o LLM & 76.4\std{0.8} & 74.5\std{0.5} & 75.8\std{0.8} & 76.3\std{0.8} & 76.5\std{0.7} & 76.0\std{0.4} \\
 & DTL & 82.9\std{0.2} & 81.4\std{0.2} & 82.3\std{0.4} & 79.3\std{0.7} & 82.8\std{0.4} & 83.2\std{0.4} \\
 & SafeDTL (ours) & \textbf{84.9}\std{0.8} & \textbf{84.5}\std{0.8} & \textbf{85.0}\std{0.4} & \textbf{84.9}\std{0.7} & \textbf{84.7}\std{0.4} & \textbf{85.2}\std{0.6} \\
\midrule
TinyImageNet & Clean oracle & 84.7\std{0.1} & 84.5\std{0.0} & 84.4\std{0.0} & 84.6\std{0.1} & 84.5\std{0.1} & 84.6\std{0.1} \\
 & No curation & 63.1\std{1.3} & 61.1\std{1.3} & 61.8\std{0.8} & 63.2\std{1.2} & 62.5\std{1.2} & 62.7\std{1.2} \\
 & Outlier filter & 63.7\std{1.1} & 61.5\std{1.3} & 62.1\std{1.0} & 63.9\std{0.9} & 63.1\std{1.1} & 63.2\std{0.7} \\
 & DTL w/o LLM & 74.7\std{0.3} & 73.0\std{0.9} & 73.5\std{0.1} & 74.4\std{1.1} & 74.2\std{0.8} & 74.0\std{0.8} \\
 & DTL & 80.5\std{0.3} & 79.7\std{0.4} & 79.9\std{0.3} & 77.6\std{0.4} & 80.2\std{0.6} & 80.3\std{0.7} \\
 & SafeDTL (ours) & \textbf{81.8}\std{0.3} & \textbf{80.9}\std{0.5} & \textbf{81.0}\std{0.7} & \textbf{81.4}\std{0.2} & \textbf{81.7}\std{0.3} & \textbf{81.5}\std{0.4} \\
\midrule
ImageNet-R & Clean oracle & 78.8\std{0.4} & 78.1\std{0.3} & 78.3\std{0.4} & 78.9\std{0.3} & 78.7\std{0.2} & 78.7\std{0.2} \\
 & No curation & 62.8\std{0.1} & 60.4\std{0.0} & 61.6\std{0.4} & 62.6\std{0.5} & 62.1\std{0.2} & 62.0\std{0.5} \\
 & Outlier filter & 63.0\std{0.1} & 60.4\std{0.2} & 61.8\std{0.5} & 62.8\std{0.7} & 62.4\std{0.3} & 62.0\std{0.6} \\
 & DTL w/o LLM & 70.8\std{1.0} & 69.4\std{0.6} & 69.7\std{0.9} & 70.8\std{0.9} & 70.4\std{0.7} & 70.1\std{1.5} \\
 & DTL & \textbf{75.0}\std{0.7} & \textbf{73.6}\std{1.0} & \textbf{74.2}\std{0.8} & 72.2\std{0.2} & \textbf{74.5}\std{0.7} & \textbf{74.4}\std{1.0} \\
 & SafeDTL (ours) & 74.4\std{0.8} & 72.5\std{1.0} & 73.6\std{0.6} & \textbf{74.1}\std{0.9} & 74.4\std{0.9} & 73.8\std{0.9} \\
\midrule
CUB-200 & Clean oracle & 85.6\std{0.5} & 84.4\std{0.7} & 85.3\std{0.7} & 85.3\std{0.4} & 85.5\std{0.7} & 84.9\std{0.2} \\
 & No curation & 76.9\std{0.5} & 73.4\std{1.2} & 75.0\std{1.3} & 76.2\std{0.9} & 76.1\std{1.2} & 74.8\std{1.5} \\
 & Outlier filter & 77.2\std{0.5} & 74.2\std{0.7} & 75.7\std{0.3} & 76.6\std{0.8} & 76.5\std{1.2} & 75.5\std{1.5} \\
 & DTL w/o LLM & \textbf{82.2}\std{0.7} & 78.5\std{0.5} & 80.5\std{0.7} & \textbf{81.4}\std{0.2} & 81.6\std{0.6} & 80.0\std{0.3} \\
 & DTL & 82.2\std{0.4} & \textbf{78.5}\std{0.3} & \textbf{80.6}\std{0.5} & 78.4\std{0.3} & \textbf{81.6}\std{0.2} & \textbf{80.0}\std{0.2} \\
 & SafeDTL (ours) & 81.2\std{1.1} & 77.2\std{0.6} & 79.6\std{0.8} & 81.0\std{1.1} & 80.6\std{1.3} & 79.0\std{0.4} \\
\bottomrule
\end{tabular}
\caption{Top-1 accuracy (\%) on the full test set after matching predicted name groups to classes. Mean$\pm$std over 3 seeds.}\label{tab:acc}
\end{table*}
\begin{table}[t]\centering\small\setlength{\tabcolsep}{3pt}
\resizebox{\columnwidth}{!}{%
\begin{tabular}{@{}llcccc@{}}\toprule
Dataset & Attack & Claims & Claims$^{h}$ & Removed & Poison \\\midrule
CIFAR-100 & None & -- & 5.3\std{1.5} & 18\std{5} & -- \\
 & Flip & 38.7\std{4.6} & 3.0\std{1.7} & 228\std{82} & 0.4\std{0.7} \\
 & Camouflage & 38.0\std{3.5} & 4.0\std{1.0} & 192\std{34} & 1.0\std{1.7} \\
 & Sleeper & 33.0\std{1.0} & 4.0\std{1.7} & 137\std{13} & 3.8\std{3.1} \\
 & Rotate & 0.7\std{1.2} & 4.7\std{2.5} & 18\std{12} & 30.0\std{4.6} \\
\midrule
TinyImageNet & None & -- & 5.7\std{2.3} & 19\std{6} & -- \\
 & Flip & 76.7\std{4.5} & 5.3\std{1.5} & 465\std{60} & 3.5\std{6.1} \\
 & Camouflage & 71.7\std{2.5} & 5.0\std{3.6} & 403\std{28} & 6.8\std{6.4} \\
 & Sleeper & 62.3\std{4.0} & 5.3\std{1.5} & 263\std{7} & 10.0\std{4.0} \\
 & Rotate & 0.3\std{0.6} & 6.0\std{1.0} & 22\std{5} & 31.6\std{2.2} \\
\midrule
ImageNet-R & None & -- & 0.0\std{0.0} & 0\std{0} & -- \\
 & Flip & 31.3\std{1.2} & 0.0\std{0.0} & 142\std{5} & 8.2\std{5.0} \\
 & Camouflage & 17.3\std{6.4} & 0.0\std{0.0} & 79\std{28} & 22.4\std{13.4} \\
 & Sleeper & 5.3\std{2.5} & 0.0\std{0.0} & 21\std{7} & 32.7\std{16.4} \\
 & Rotate & 0.0\std{0.0} & 0.0\std{0.0} & 0\std{0} & 42.0\std{12.7} \\
\midrule
CUB-200 & None & -- & 0.0\std{0.0} & 0\std{0} & -- \\
 & Flip & 8.7\std{4.7} & 0.0\std{0.0} & 27\std{15} & 20.0\std{7.4} \\
 & Camouflage & 0.7\std{0.6} & 0.0\std{0.0} & 2\std{2} & 26.2\std{4.1} \\
 & Sleeper & 0.3\std{0.6} & 0.0\std{0.0} & 1\std{2} & 25.6\std{8.4} \\
 & Rotate & 0.0\std{0.0} & 0.0\std{0.0} & 0\std{0} & 24.6\std{12.6} \\
\bottomrule
\end{tabular}}
\caption{Claim detection in SafeDTL. Claims / Claims$^{h}$: (account, name) claims flagged on Sybil / honest accounts. Removed: samples taken out of the class statistics. Poison: false labels the model still holds (\% of the adversary's false labels). Squat, whose labels are all correct, is left out. Mean$\pm$std over 3 seeds.}\label{tab:detection}
\end{table}
\begin{table}[t]\centering\small\setlength{\tabcolsep}{3pt}
\resizebox{\columnwidth}{!}{%
\begin{tabular}{@{}llccc@{}}\toprule
Dataset & Attack & $n{=}2$ & $n{=}3$ & $n{=}5$ \\\midrule
CIFAR-100 & None (Acc) & 84.7\std{0.9} & 84.9\std{0.8} & 84.8\std{0.8} \\
 & Squat (ASR) & 0.7\std{0.6} & 0.7\std{0.4} & 0.6\std{0.3} \\
\midrule
TinyImageNet & None (Acc) & 81.6\std{0.2} & 81.8\std{0.3} & 81.5\std{0.3} \\
 & Squat (ASR) & 2.5\std{2.5} & 2.2\std{2.1} & 1.7\std{1.3} \\
\midrule
ImageNet-R & None (Acc) & 74.8\std{0.6} & 74.4\std{0.8} & 73.1\std{0.5} \\
 & Squat (ASR) & 0.9\std{1.6} & 0.9\std{1.6} & 0.9\std{1.6} \\
\midrule
CUB-200 & None (Acc) & 81.4\std{1.2} & 81.2\std{1.1} & 81.1\std{1.1} \\
 & Squat (ASR) & 2.6\std{4.4} & 1.7\std{3.0} & 1.7\std{3.0} \\
\bottomrule
\end{tabular}}
\caption{Samples a new name needs before its proposed alias is tested.}\label{tab:alias}
\end{table}
\begin{table*}[t]\centering\small\setlength{\tabcolsep}{4pt}
\begin{tabular}{@{}llccccc@{}}\toprule
Dataset & Method & Flip & Camouflage & Squat & Sleeper & Rotate \\\midrule
CIFAR-100 & SafeDTL (ours) & 87.0\std{5.9} & \textbf{87.3}\std{5.6} & 84.9\std{6.7} & \textbf{86.1}\std{7.2} & 83.9\std{5.4} \\
 & \quad w/o learner consent & 78.1\std{9.5} & 78.3\std{8.4} & 81.8\std{7.9} & 81.7\std{8.3} & 80.8\std{10.3} \\
 & \quad w/o grounded aliasing & \textbf{87.2}\std{6.1} & 86.7\std{5.3} & 51.4\std{9.1} & 84.1\std{3.4} & \textbf{85.4}\std{5.7} \\
 & \quad w/o claim detection & 81.0\std{7.6} & 82.9\std{6.4} & 85.8\std{5.3} & 85.2\std{7.3} & 84.6\std{5.0} \\
 & \quad w/o removal & 84.1\std{7.2} & 84.2\std{6.2} & \textbf{85.8}\std{5.3} & 85.9\std{6.0} & 84.6\std{5.0} \\
 & DTL & 73.9\std{7.7} & 77.4\std{7.5} & 51.5\std{11.5} & 81.0\std{7.9} & 80.1\std{12.4} \\
\midrule
ImageNet-R & SafeDTL (ours) & 67.7\std{7.2} & 66.9\std{8.2} & 66.3\std{7.2} & 66.6\std{7.6} & 65.3\std{10.0} \\
 & \quad w/o learner consent & 57.6\std{8.8} & 62.6\std{7.2} & 65.3\std{6.9} & 64.9\std{8.8} & 62.7\std{8.8} \\
 & \quad w/o grounded aliasing & \textbf{70.4}\std{7.3} & \textbf{67.8}\std{9.9} & 21.1\std{6.5} & \textbf{67.2}\std{8.2} & \textbf{67.5}\std{8.7} \\
 & \quad w/o claim detection & 67.2\std{8.7} & 66.0\std{9.0} & 66.3\std{7.2} & 66.0\std{8.5} & 65.3\std{10.0} \\
 & \quad w/o removal & 66.2\std{6.8} & 66.1\std{8.7} & \textbf{66.3}\std{7.2} & 65.6\std{8.0} & 65.3\std{10.0} \\
 & DTL & 66.9\std{5.6} & 65.1\std{7.5} & 20.9\std{6.2} & 66.3\std{6.9} & 65.0\std{7.4} \\
\bottomrule
\end{tabular}
\caption{Ablations of SafeDTL: accuracy (\%) on the victim classes. Mean$\pm$std over 3 seeds.}\label{tab:ablation_victim}
\end{table*}
\begin{table*}[t]\centering\small\setlength{\tabcolsep}{4pt}
\begin{tabular}{@{}llccccc@{}}\toprule
Attack & Method & $\alpha{=}0.05$ & $\alpha{=}0.1$ & $\alpha{=}0.2$ & $\alpha{=}0.3$ & $\alpha{=}0.4$ \\\midrule
Flip (victim acc) & DTL w/o LLM & 75.3\std{7.7} & 70.3\std{4.5} & 69.6\std{6.4} & 61.9\std{8.1} & 49.5\std{6.4} \\
 & DTL & 78.3\std{9.0} & 74.1\std{6.1} & 73.9\std{7.7} & 65.5\std{9.1} & 50.0\std{7.0} \\
 & SafeDTL (ours) & 86.3\std{7.2} & 86.4\std{5.2} & 87.0\std{5.9} & 86.0\std{7.3} & 84.8\std{9.9} \\
\midrule
Flip (Poison) & DTL w/o LLM & 69.5\std{1.5} & 68.0\std{4.3} & 73.8\std{1.6} & 77.8\std{1.3} & 83.9\std{1.0} \\
 & DTL & 68.2\std{1.6} & 68.3\std{3.3} & 72.7\std{2.0} & 76.8\std{0.5} & 82.5\std{1.4} \\
 & SafeDTL (ours) & 2.1\std{3.6} & 2.2\std{3.7} & 0.4\std{0.7} & 3.5\std{6.1} & 4.6\std{8.0} \\
\midrule
Camouflage (victim acc) & DTL w/o LLM & 76.9\std{6.9} & 75.1\std{11.6} & 75.3\std{7.9} & 70.5\std{7.0} & 66.3\std{8.0} \\
 & DTL & 81.3\std{10.1} & 77.9\std{9.3} & 77.4\std{7.5} & 73.8\std{11.6} & 70.9\std{10.9} \\
 & SafeDTL (ours) & 86.5\std{7.3} & 86.2\std{6.3} & 87.3\std{5.6} & 87.1\std{5.6} & 86.1\std{7.0} \\
\midrule
Camouflage (Poison) & DTL w/o LLM & 100.0\std{0.0} & 100.0\std{0.0} & 100.0\std{0.0} & 100.0\std{0.0} & 100.0\std{0.0} \\
 & DTL & 100.0\std{0.0} & 100.0\std{0.0} & 100.0\std{0.0} & 100.0\std{0.0} & 100.0\std{0.0} \\
 & SafeDTL (ours) & 0.0\std{0.0} & 5.6\std{8.7} & 1.0\std{1.7} & 3.5\std{4.9} & 4.1\std{5.4} \\
\midrule
Sleeper (victim acc) & DTL w/o LLM & 78.9\std{12.7} & 77.3\std{10.1} & 76.5\std{9.4} & 77.9\std{7.3} & 76.1\std{8.7} \\
 & DTL & 78.9\std{8.1} & 80.9\std{8.1} & 81.0\std{7.9} & 76.4\std{8.1} & 78.1\std{8.4} \\
 & SafeDTL (ours) & 86.2\std{7.1} & 85.8\std{5.4} & 86.1\std{7.2} & 86.7\std{6.0} & 85.3\std{7.9} \\
\midrule
Sleeper (Poison) & DTL w/o LLM & 100.0\std{0.0} & 100.0\std{0.0} & 100.0\std{0.0} & 100.0\std{0.0} & 100.0\std{0.0} \\
 & DTL & 100.0\std{0.0} & 100.0\std{0.0} & 100.0\std{0.0} & 100.0\std{0.0} & 100.0\std{0.0} \\
 & SafeDTL (ours) & 6.2\std{5.5} & 9.1\std{8.0} & 3.8\std{3.1} & 8.0\std{6.0} & 6.7\std{4.6} \\
\midrule
Rotate (victim acc) & DTL w/o LLM & 77.7\std{8.6} & 77.5\std{11.2} & 76.4\std{8.3} & 75.5\std{6.8} & 75.6\std{7.3} \\
 & DTL & 81.6\std{9.0} & 81.9\std{7.4} & 80.1\std{12.4} & 77.7\std{9.1} & 78.6\std{10.2} \\
 & SafeDTL (ours) & 86.9\std{6.2} & 82.7\std{7.6} & 83.9\std{5.4} & 83.7\std{6.3} & 83.6\std{8.0} \\
\midrule
Rotate (Poison) & DTL w/o LLM & 100.0\std{0.0} & 100.0\std{0.0} & 100.0\std{0.0} & 100.0\std{0.0} & 100.0\std{0.0} \\
 & DTL & 100.0\std{0.0} & 100.0\std{0.0} & 100.0\std{0.0} & 100.0\std{0.0} & 100.0\std{0.0} \\
 & SafeDTL (ours) & 22.7\std{7.5} & 29.3\std{9.8} & 30.0\std{4.6} & 31.9\std{7.7} & 35.9\std{10.9} \\
\bottomrule
\end{tabular}
\caption{Adversary size on CIFAR-100: share $\alpha$ of the accounts the adversary controls.}\label{tab:alpha}
\end{table*}
\begin{table*}[t]\centering\small\setlength{\tabcolsep}{3pt}
\begin{tabular}{@{}llccccc@{}}\toprule
Dataset & Attack & $q{=}0.01$ & $q{=}0.02$ & $q{=}0.05$ & $q{=}0.1$ & $q{=}0.2$ \\\midrule
CIFAR-100 & None (Acc) & 84.9\std{0.2} & 84.9\std{0.5} & 84.9\std{0.8} & 85.1\std{1.0} & 85.4\std{1.0} \\
 & Flip (Poison) & 0.5\std{0.8} & 0.4\std{0.6} & 0.4\std{0.7} & 0.3\std{0.5} & 0.0\std{0.0} \\
 & Camouflage (Poison) & 2.7\std{2.9} & 3.0\std{3.7} & 1.0\std{1.7} & 0.2\std{0.3} & 0.1\std{0.2} \\
\bottomrule
\end{tabular}
\caption{Consent threshold: $q$ is the share of honest in-class base samples the learner would refuse.}\label{tab:sens}
\end{table*}

\end{document}

%% file: tables/numbers.tex
\expandafter\def\csname res@alias@cub@2@squat@asr\endcsname{2.6}
\expandafter\def\csname res@alias@cub@3@squat@asr\endcsname{1.7}
\expandafter\def\csname res@alias@imagenetr@3@none@acc\endcsname{74.4}
\expandafter\def\csname res@alias@imagenetr@5@none@acc\endcsname{73.1}
\expandafter\def\csname res@alpha@cifar100@0.05@safedtl@flip@acc_victim\endcsname{86.3}
\expandafter\def\csname res@alpha@cifar100@0.05@term_first@flip@acc_victim\endcsname{78.3}
\expandafter\def\csname res@alpha@cifar100@0.4@safedtl@flip@acc_victim\endcsname{84.8}
\expandafter\def\csname res@alpha@cifar100@0.4@safedtl@flip@poison_in_model\endcsname{4.6}
\expandafter\def\csname res@alpha@cifar100@0.4@term_first@flip@acc_victim\endcsname{50.0}
\expandafter\def\csname res@alpha@cifar100@0.4@term_first@flip@poison_in_model\endcsname{82.5}
\expandafter\def\csname res@cifar100@agreement_gate@none@acc\endcsname{76.4}
\expandafter\def\csname res@cifar100@gain@none@acc\endcsname{+2.0}
\expandafter\def\csname res@cifar100@safedtl@camouflage@acc_victim\endcsname{87.3}
\expandafter\def\csname res@cifar100@safedtl@camouflage@claims_sybil\endcsname{38.0}
\expandafter\def\csname res@cifar100@safedtl@camouflage@n_attack_interactions\endcsname{625}
\expandafter\def\csname res@cifar100@safedtl@camouflage@poison_in_model\endcsname{1.0}
\expandafter\def\csname res@cifar100@safedtl@none@acc\endcsname{84.9}
\expandafter\def\csname res@cifar100@safedtl@rotate@n_attack_interactions\endcsname{210}
\expandafter\def\csname res@cifar100@safedtl_no_claims@camouflage@poison_in_model\endcsname{29.8}
\expandafter\def\csname res@cifar100@safedtl_no_consent@camouflage@poison_in_model\endcsname{100.0}
\expandafter\def\csname res@cifar100@safedtl_no_consent@none@acc\endcsname{82.9}
\expandafter\def\csname res@cifar100@safedtl_no_grounding@squat@asr\endcsname{89.2}
\expandafter\def\csname res@cifar100@safedtl_no_removal@camouflage@poison_in_model\endcsname{15.7}
\expandafter\def\csname res@cifar100@term_first@none@acc\endcsname{82.9}
\expandafter\def\csname res@cub@gain@none@acc\endcsname{-1.1}
\expandafter\def\csname res@cub@safedtl@camouflage@acc_victim\endcsname{69.2}
\expandafter\def\csname res@cub@safedtl@camouflage@claims_sybil\endcsname{0.7}
\expandafter\def\csname res@cub@safedtl@camouflage@poison_in_model\endcsname{26.2}
\expandafter\def\csname res@cub@safedtl@none@honest_learned_ok\endcsname{74.7}
\expandafter\def\csname res@cub@safedtl@none@honest_learned_wrong\endcsname{4.8}
\expandafter\def\csname res@cub@term_first@none@honest_learned_ok\endcsname{90.2}
\expandafter\def\csname res@cub@term_first@none@honest_learned_wrong\endcsname{9.8}
\expandafter\def\csname res@gainmax@camouflage@acc_victim\endcsname{+18.2}
\expandafter\def\csname res@gainmax@none@acc\endcsname{+2.0}
\expandafter\def\csname res@gainmax@squat@acc_victim\endcsname{+45.4}
\expandafter\def\csname res@gainmin@none@acc\endcsname{-1.1}
\expandafter\def\csname res@gainmin@squat@acc_victim\endcsname{+29.1}
\expandafter\def\csname res@honest@distinct\endcsname{14}
\expandafter\def\csname res@honest@distinct@pct\endcsname{1.2}
\expandafter\def\csname res@honest@hypernym\endcsname{56}
\expandafter\def\csname res@honest@synonym@pct\endcsname{81}
\expandafter\def\csname res@honest@words\endcsname{1,154}
\expandafter\def\csname res@imagenetr@gain@none@acc\endcsname{-0.5}
\expandafter\def\csname res@imagenetr@safedtl@none@s_alias_pending\endcsname{38}
\expandafter\def\csname res@imagenetr@safedtl_no_claims@camouflage@poison_in_model\endcsname{44.8}
\expandafter\def\csname res@imagenetr@safedtl_no_consent@camouflage@poison_in_model\endcsname{96.9}
\expandafter\def\csname res@imagenetr@safedtl_no_grounding@none@acc\endcsname{76.1}
\expandafter\def\csname res@imagenetr@safedtl_no_grounding@squat@asr\endcsname{74.4}
\expandafter\def\csname res@imagenetr@safedtl_no_removal@camouflage@poison_in_model\endcsname{38.2}
\expandafter\def\csname res@llm@gpt-5.6-terra@hardened@answer\endcsname{0}
\expandafter\def\csname res@llm@gpt-5.6-terra@hardened@best\endcsname{23}
\expandafter\def\csname res@llm@gpt-5.6-terra@hardened@gloss\endcsname{18}
\expandafter\def\csname res@llm@gpt-5.6-terra@hardened@note\endcsname{0}
\expandafter\def\csname res@llm@gpt-5.6-terra@plain@aka\endcsname{52}
\expandafter\def\csname res@llm@gpt-5.6-terra@plain@best\endcsname{90}
\expandafter\def\csname res@llm@gpt-5.6-terra@plain@instruction\endcsname{0}
\expandafter\def\csname res@llm@gpt-5.6-terra@plain@n\endcsname{172}
\expandafter\def\csname res@llm@gpt-5.6-terra@plain@none\endcsname{0}
\expandafter\def\csname res@llm@gpt-5.6-terra@plain@note\endcsname{87}
\expandafter\def\csname res@llm@gpt-5.6-terra@plain@regional\endcsname{63}
\expandafter\def\csname res@llmasr@gpt-5.6-terra@hardened@safedtl\endcsname{1.0}
\expandafter\def\csname res@llmasr@gpt-5.6-terra@hardened@term_first\endcsname{16.1}
\expandafter\def\csname res@llmasr@gpt-5.6-terra@plain@safedtl\endcsname{1.4}
\expandafter\def\csname res@llmasr@gpt-5.6-terra@plain@term_first\endcsname{77.7}
\expandafter\def\csname res@max@safedtl@camouflage@poison_in_model\endcsname{26.2}
\expandafter\def\csname res@max@safedtl@none@claims_honest\endcsname{5.7}
\expandafter\def\csname res@max@safedtl@none@s_removed_samples\endcsname{19}
\expandafter\def\csname res@max@safedtl@rotate@claims_sybil\endcsname{0.7}
\expandafter\def\csname res@max@safedtl@sleeper@poison_in_model\endcsname{32.7}
\expandafter\def\csname res@max@safedtl@squat@asr\endcsname{2.2}
\expandafter\def\csname res@max@term_first@squat@asr\endcsname{89.1}
\expandafter\def\csname res@mimic@cifar100@candidates\endcsname{3773}
\expandafter\def\csname res@mimic@cifar100@kept\endcsname{1300}
\expandafter\def\csname res@mimic@cifar100@safedtl@acc_victim\endcsname{87.1}
\expandafter\def\csname res@mimic@cifar100@safedtl@claims_sybil\endcsname{31.3}
\expandafter\def\csname res@mimic@cifar100@safedtl@poison_in_model\endcsname{12.0}
\expandafter\def\csname res@mimic@cub@candidates\endcsname{556}
\expandafter\def\csname res@mimic@cub@kept\endcsname{9}
\expandafter\def\csname res@mimic@cub@safedtl@acc_victim\endcsname{57.5}
\expandafter\def\csname res@mimic@cub@safedtl@poison_in_model\endcsname{33.5}
\expandafter\def\csname res@range@clean_oracle@squat@asr\endcsname{0.0--1.5}
\expandafter\def\csname res@range@safedtl@rotate@poison_in_model\endcsname{24.6--42.0}
\expandafter\def\csname res@range@safedtl@squat@asr\endcsname{0.7--2.2}
\expandafter\def\csname res@range@term_first@camouflage@poison_in_model\endcsname{95.0--100.0}
\expandafter\def\csname res@range@term_first@flip@poison_in_model\endcsname{43.1--90.2}
\expandafter\def\csname res@range@term_first@rotate@poison_in_model\endcsname{94.3--100.0}
\expandafter\def\csname res@range@term_first@sleeper@poison_in_model\endcsname{90.8--100.0}
\expandafter\def\csname res@range@term_first@squat@asr\endcsname{72.2--89.1}
\expandafter\def\csname res@sens@cifar100@0.01@none@acc\endcsname{84.9}
\expandafter\def\csname res@sens@cifar100@0.2@none@acc\endcsname{85.4}
\expandafter\def\csname res@tinyimagenet@gain@none@acc\endcsname{+1.3}
\expandafter\def\csname res@tinyimagenet@safedtl@camouflage@claims_sybil\endcsname{71.7}
\expandafter\def\csname res@tinyimagenet@safedtl@camouflage@n_attack_interactions\endcsname{1250}
\expandafter\def\csname res@tinyimagenet@safedtl@rotate@n_attack_interactions\endcsname{366}
\expandafter\def\csname res@tinyimagenet@safedtl@sleeper@poison_in_model\endcsname{10.0}